\pdfoutput=1

\documentclass[10pt,twocolumn,letterpaper]{article}
\usepackage[pagenumbers]{cvpr}
\usepackage{graphicx,booktabs,multirow,amsmath,amssymb,xcolor}
\usepackage{algorithm}
\usepackage{algpseudocode}
\usepackage[pagebackref]{hyperref}
\usepackage[capitalize]{cleveref}
\usepackage{tabularx,array,placeins}
\newcolumntype{L}{>{\raggedright\arraybackslash}X}

\def\confName{CVPR}
\def\confYear{2027}

\newcommand{\sig}{\sigma}

\title{CliffStop: How many steps do WAMs need?}
\author{
Hepeng Fan$^{1}$ \quad Xifeng Xue$^{2}$ \quad Yue Ma$^{3}$ \quad Guolei Sun$^{2}$\\[2pt]
Haotong Qin$^{4}$ \quad Konrad Schindler$^{1}$ \quad Zixiang Zhao$^{1}$\thanks{Corresponding author: \texttt{zixiang.zhao@ethz.ch}.}\\[2pt]
$^{1}$ETH Zurich \enspace $^{2}$Nankai University \enspace $^{3}$Tsinghua University \enspace $^{4}$The Hong Kong Polytechnic University\\[2pt]
{\small\urlstyle{same}{Project page:} \url{https://happen-fan.github.io/cliffstop/}}
}

\begin{document}
\maketitle
\begin{abstract}
World-Action Models (WAMs) generate actions by imagining future visual states. Released WAMs keep the iterative denoising of video generation and call the denoiser many times for every control chunk. Few-step inference has so far required costly distillation, and it still comes with a clear drop in success rate. We find that most of these calls are unnecessary: with well-placed calls, the success rate of released WAMs holds down to 3 to 4 calls per chunk and drops sharply below that. We introduce CliffStop, a training-free stopping rule that determines how many denoiser calls a released WAM needs, and which ones. CliffStop records the released policy once and replays the recorded chunks offline under shorter schedules. It then measures the fraction of chunks whose actions change by more than the policy itself varies across noise samples. As calls are added, this fraction falls sharply and then stays low. CliffStop stops at the first schedule where the fraction is low and one more call yields little further reduction. On RoboTwin 2.0, across three released WAMs, the selected schedules change the success rate by $-0.7$ to $+0.1$ points and speed up denoising by $3.6\times$ to $18.3\times$. Once no more calls can be removed, CliffStop+R makes the remaining calls shallower: the same replay picks which transformer blocks each call can skip, and low-rank adapters repair them. On LingBot-VA, with 1.5 GPU-hours of training, it raises the denoising speed-up from $18.3\times$ to $22.1\times$ while staying within 0.4 points of the released success rate.
\end{abstract}

\section{Introduction}
\label{sec:intro}

\begin{figure}[t]
\centering
\includegraphics[width=\linewidth]{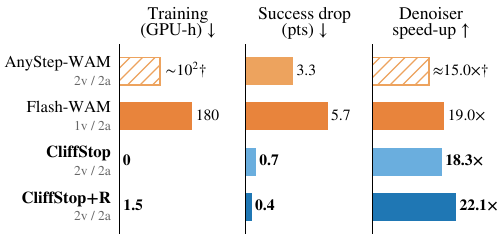}
\caption{\textbf{Training cost, success-rate drop, and inference speed-up.} Comparison of few-step methods on LingBot-VA and RoboTwin~2.0. CliffStop reaches a speed-up comparable to distilled models without training and with a smaller drop in success rate. Drops and speed-ups are relative to each method’s reported baseline; labels such as 2v/2a give video/action steps per chunk. Hatched bars ($\dagger$) denote estimates.}
\label{fig:teaser}
\end{figure}

World-Action Models (WAMs) generate actions by imagining future visual states. They inherit the iterative denoising process of video generation, requiring repeated network calls to produce each action chunk at substantial computational cost~\cite{motus2026,lingbotva2026,fasterwam2026}. Flash-WAM and AnyStep-WAM reduce this cost through distillation, demonstrating that actions can be generated with far fewer denoiser calls~\cite{flashwam2026,anystep2026}. However, these methods require additional training, and task success declines at low step counts (Fig.~\ref{fig:teaser}). We investigate whether existing WAMs can generate actions with fewer denoiser calls without distillation.

\begin{figure}[t]
  \centering
  \includegraphics[width=\linewidth]{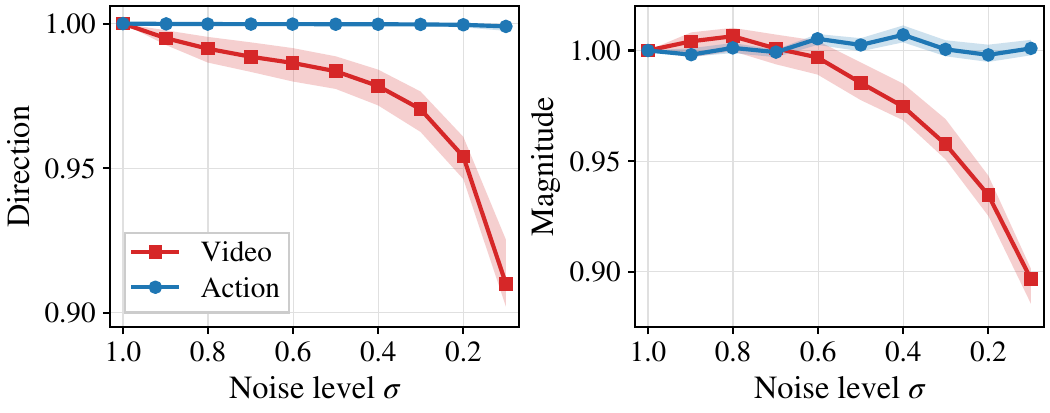}
  \caption{\textbf{Action velocities are more stable than video velocities during denoising.} For each denoiser call of Motus, \emph{Direction} is the cosine similarity between the predicted velocity and the velocity at the first call, and \emph{Magnitude} is the ratio of their norms. Lines show the median and bands the interquartile range over 24 observations from four RoboTwin 2.0 tasks.}
  \label{fig:velocity-motivation}
\vspace{-4pt}%
\end{figure}

We examine the velocities predicted by Motus during denoising and find that action velocities remain close to their initial direction and magnitude, while video velocities change substantially (Fig.~\ref{fig:velocity-motivation}). This suggests that fewer evaluations may suffice to generate actions. The challenge is to determine how many calls to retain and where to place them while preserving task performance. Selecting both by closed-loop success requires evaluating many combinations of call budgets and positions, and a single candidate evaluation on the full RoboTwin 2.0 protocol takes more than 200 GPU-hours. We therefore seek an offline criterion that can guide this selection by measuring how candidate schedules change the model’s actions.

\begin{figure*}[t]
  \centering
  \includegraphics[width=\textwidth]{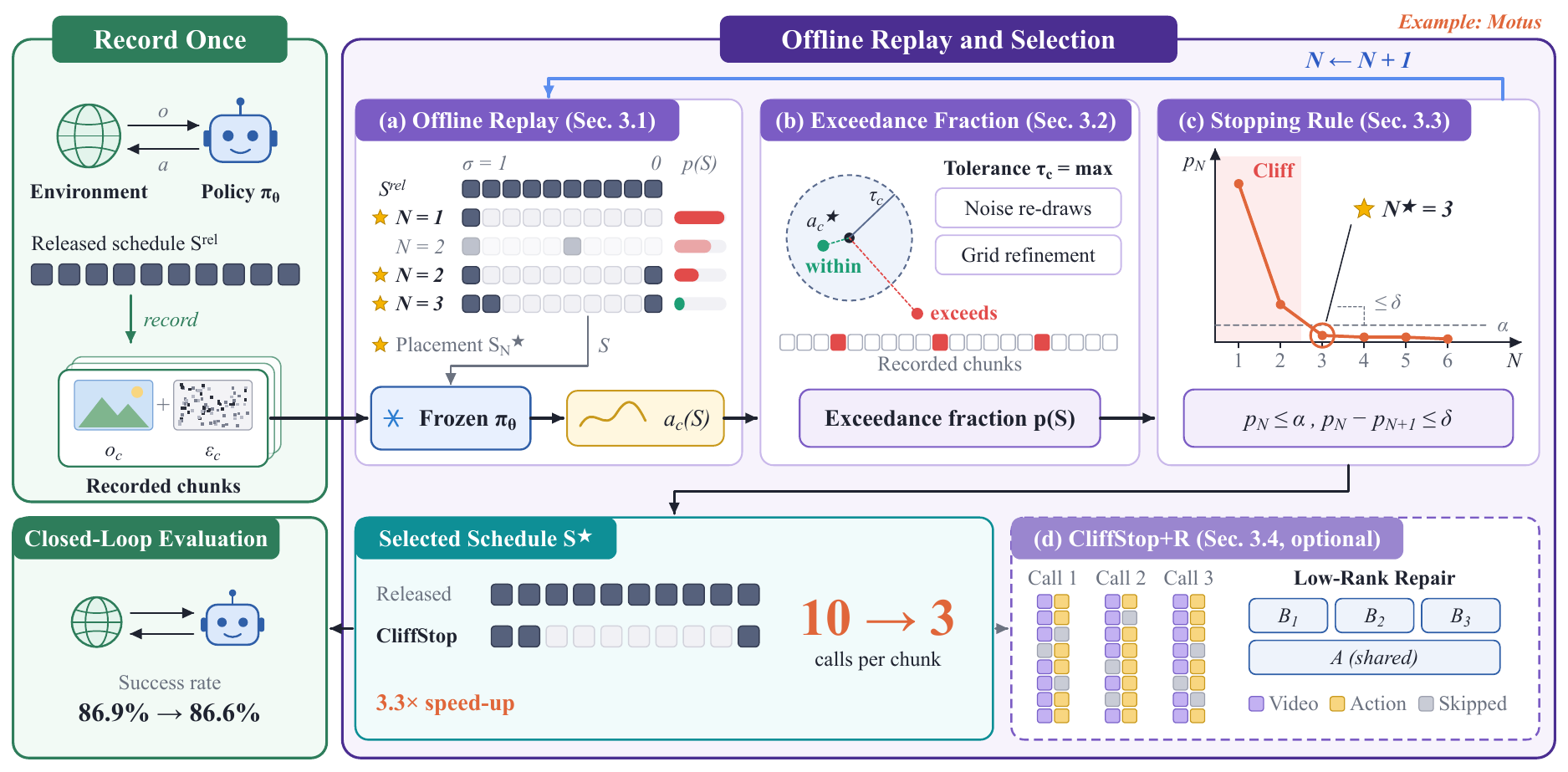}
  \caption{\textbf{CliffStop overview, illustrated with Motus.} (a) The released policy is recorded once, and candidate schedules are replayed offline and scored by the exceedance fraction $p(S)$. (b) $p(S)$ is the fraction of chunks whose action deviates from the reference by more than the tolerance $\tau_c$. (c) Calls are added until $p_N\le\alpha$ and one more call lowers it by at most $\delta$; the selected schedule is then evaluated once in closed loop. (d) CliffStop+R optionally skips blocks in the remaining calls and repairs them with low-rank updates. Placements other than the selected one and the curve in (c) are schematic; measured values are in Fig.~\ref{fig:fraction_sr}(a).}
  \label{fig:cliffstop}
\vspace{-4pt}%
\end{figure*}

To this end, we introduce CliffStop, a training-free rule that selects the number and placement of denoiser calls by offline replay. Candidate schedules are replayed on the same recorded observations and initial noise, so that differences in their actions arise from the schedule alone. To judge these differences relative to the policy’s own variability, we measure how much the reference action changes when the initial noise is resampled and when its integration grid is refined, and use the larger of the two changes as a tolerance for each chunk. We score each candidate by its exceedance fraction: the fraction of chunks whose action deviation from the reference exceeds this tolerance. Among schedules with the same number of calls, CliffStop selects the placement with the lowest fraction. As calls are added, this fraction falls sharply and then stays low (illustrated in Fig.~\ref{fig:cliffstop}(c); measured in Fig.~\ref{fig:fraction_sr}(a)). CliffStop selects the smallest call budget at which the fraction is low and adding one more call yields little further reduction.

We evaluate CliffStop on three released WAMs on RoboTwin 2.0: LingBot-VA~\cite{lingbotva2026}, Motus~\cite{motus2026} and Fast-WAM~\cite{fastwam2026}. For example, on Fast-WAM the selected schedule uses 3 denoiser calls per chunk instead of 11, and the average success rate changes from 91.9\% to 92.0\%. Results on the other two models are similar (Table~\ref{tab:three}). As shown in Fig.~\ref{fig:teaser}, CliffStop on LingBot-VA reaches a speed-up comparable to distilled few-step models, with a smaller loss in success rate and no training. These results demonstrate that existing WAMs can generate actions with substantially fewer denoiser calls while retaining task performance.

CliffStop reduces the number of denoiser calls, but each remaining call still runs the full network.
Prior work has reduced inference cost through intermediate feature reuse and structural compression~\cite{deepcache2024,efficientvla2025}.
Drawing on studies of transformer depth redundancy and pruning~\cite{deeperlayers2024,shortgpt2025,tinyfusion2025}, we introduce CliffStop+R, an optional extension that reduces the depth of the retained calls.
With the selected schedule fixed, offline replay identifies transformer blocks to skip according to their effect on the output actions.
Low-rank adapters~\cite{lora2022} then compensate for the changes introduced by skipping, using a small amount of training.
CliffStop+R thus complements schedule selection by reducing the computation within each retained call.

Our contributions are as follows:
\begin{itemize}
  \item We find that the success rate of released WAMs does not degrade gradually as denoiser calls are removed. With well-placed calls, it stays close to the released level down to 3 to 4 calls per chunk, and one call fewer costs up to 29 points. This drop is already visible offline in the deviation of the generated actions from the reference.
  \item We propose CliffStop, a training-free rule that selects both the number and the placement of denoiser calls
  by offline replay on one recording of the released policy, without
  closed-loop search. An optional extension, CliffStop+R, skips
  transformer blocks in the remaining calls and repairs them with
  low-rank updates.
  \item On three released WAMs, the schedules selected by CliffStop closely
  match the released success rates on RoboTwin 2.0 without any
  training. The schedule selected in simulation transfers
  unchanged to a real robot, succeeding in 98 of 120 trials
  against 97 for the released schedule. CliffStop+R further
  raises the whole-chunk speed-up to $9.4\times$ on LingBot-VA
  and $4.0\times$ on Motus.
\end{itemize}

\section{Related Work}
\label{sec:related}

\paragraph{World-Action Models.}
Diffusion and flow matching enable expressive action policies~\cite{diffusionpolicy2025,pi02025,rdt2025,grootn12025}.
Predictive policies further exploit video plans and visual representations~\cite{unipi2023,vpp2025,dreamvla2025}.
Video pretraining supports joint visual and action prediction~\cite{gr12024,gr22024}.
Unified video-action models support policy learning and dynamics prediction~\cite{uva2025,uwm2025,genie2026}.
Generative video models likewise couple future prediction with action generation~\cite{lingbotva2026,motus2026,dreamzero2026,cosmospolicy2026}.
UniVLA and WorldVLA use autoregressive multimodal modeling~\cite{univla2026,worldvla2025}, while Kairos learns unified world representations for control~\cite{kairosworld2026}.
To reduce inference cost, Fast-WAM omits future generation, whereas Faster-WAM computes future representations once and selectively reuses them during action denoising~\cite{fastwam2026,fasterwam2026}.
These architectural advances improve deployment efficiency, but choosing the number and placement of denoiser calls within a frozen WAM remains a separate inference problem: Fast-WAM, for example, still runs 11 calls per chunk as released.
We therefore study the redundancy of iterative generation and the scope for compressing inference in released WAMs.

\paragraph{Few-Step Inference.}
Distillation enables generation in one or a few steps through progressive step reduction, consistency constraints~\cite{progressivedistillation2022,consistencymodels2023,lcm2023,ctm2024}, or distribution matching~\cite{dmd2024,dmd22024}.
These ideas accelerate action generation in Consistency Policy and OneDP~\cite{consistencypolicy2024,onedp2024} and extend to joint video and action generation in Flash-WAM and AnyStep-WAM~\cite{flashwam2026,anystep2026}, although they require additional model training.
An alternative keeps pretrained models frozen and reduces network evaluations by improving sampling procedures and numerical integration~\cite{ddim2021,dpmsolver2022,deis2023,unipc2023}.
Schedule optimization further improves call placement using numerical error, distributional discrepancy, or trajectory geometry~\cite{optimizedtimesteps2024,ays2024,gits2024}, but these methods do not determine the number of steps.
CliffStop determines both the number and the placement of denoiser calls by offline replay on a frozen WAM, without training.
The two choices are separable, so CliffStop can also supply only the number of calls and be combined with any of these optimizers.

\paragraph{Per-Call Cost.}
A complementary direction keeps the number of calls and makes each call cheaper, by reusing intermediate features across steps~\cite{deepcache2024,efficientvla2025} or by removing redundant transformer blocks~\cite{deeperlayers2024,shortgpt2025,tinyfusion2025}.
The trade-off between fewer steps and cheaper steps has been studied for diffusion models~\cite{postdiff2025}.
CliffStop+R applies block skipping after the number of calls has been fixed, and repairs the skipped blocks with low-rank adapters~\cite{lora2022}.

\section{Method}
\label{sec:method}

\subsection{Policy and Schedule}

Consider a WAM policy $\pi_\theta$ with frozen parameters $\theta$. Given an observation $o$ and an initial noise $\epsilon$, it produces an action chunk $a$ by integrating a learned velocity field from noise level $\sigma=1$ to $\sigma=0$. A schedule $S$ specifies the noise levels at which the denoiser is called, and we write $a=\pi_\theta(o,\epsilon;S)$. We denote by $S^{\mathrm{rel}}$ the schedule of the released sampler and refer to $\pi_\theta$ run with $S^{\mathrm{rel}}$ as the released policy. We count every forward pass of the denoising network as one call, whether it updates the video, the action, or both, and whether or not it advances the sampler: a forward that only writes the video cache is also a call.

We run the released policy once in its environment and store the inputs of every control chunk, i.e., the observation $o_c$ and the initial noise $\epsilon_c$ for $c=1,\dots,C$. A schedule $S$ is then evaluated by ``replay'' on these stored inputs (Fig.~\ref{fig:cliffstop}(a)):
\begin{equation}
a_c(S)=\pi_\theta(o_c,\epsilon_c;S).
\end{equation}
Here, replay means that the policy is not run in the environment again: it only recomputes the action of each recorded chunk under a different schedule.

Since all schedules are replayed on the same observations and noise, the comparison between two schedules is paired: any difference between $a_c(S)$ and $a_c(S')$ comes from the schedule alone. Replaying $S^{\mathrm{rel}}$ reproduces the recorded actions, i.e., replay performs the same computation as online inference.

\subsection{Tolerance and Exceedance Fraction}
\label{sec:action-deviation}

We measure deviations against the action of the released policy on the same inputs, $a_c^{\star}=\pi_\theta(o_c,\epsilon_c;S^{\mathrm{rel}})$, which we call the reference action.

Let $d(a,a')$ denote the distance between two action chunks, computed between the corresponding end-effector positions and averaged over both arms and over the chunk, in millimeters. The deviation of a schedule $S$ on chunk $c$ is then $d(a_c(S),a_c^{\star})$.

Since the output of the policy depends on the sampled noise and the reference is computed numerically, the reference itself varies without any change to the policy. We consider two such variations. The first is the initial noise: we re-draw it $K$ times and recompute the reference, which gives $a_c^{\star}(\epsilon_c^{(k)})$ for $k=1,\dots,K$. The second is the integration step size: we replay the same inputs on a finer grid (Sec.~\ref{sec:setup}), which gives $a_c^{\mathrm{fine}}$.

We define the \textbf{tolerance} of chunk $c$ as the larger of the two resulting distances, where the first is averaged over the re-draws:
\begin{equation}
\begin{aligned}
\tau_c=\max\Bigl(&\frac{1}{K}\sum_{k=1}^{K}d\bigl(a_c^{\star}(\epsilon_c^{(k)}),a_c^{\star}\bigr),\\
                &d\bigl(a_c^{\mathrm{fine}},a_c^{\star}\bigr)\Bigr).
\end{aligned}
\end{equation}
The first term is the noise variation and the second the numerical error of the reference. Intuitively, a schedule whose deviation stays below $\tau_c$ differs from the policy no more than the policy differs from itself on average (Fig.~\ref{fig:cliffstop}(b)).

We summarize a schedule by its \textbf{exceedance fraction}, the fraction of chunks on which its deviation exceeds the tolerance:
\begin{equation}
p(S)=\frac{1}{C}\sum_{c=1}^{C}\mathbf{1}\Bigl[d\bigl(a_c(S),a_c^{\star}\bigr)>\tau_c\Bigr].
\end{equation}
Here, $p(S)$ is an offline statistic of action deviation, computed from the recorded chunks alone. A value of $p(S)$ close to zero means that the schedule cannot be told apart from the reference on almost every chunk. It is not a failure rate, and its relation to closed-loop success is established empirically in Sec.~\ref{sec:analysis}.

\subsection{Placement and Stopping Rule}
\label{sec:rule}

Let $\mathcal{S}_N$ denote the set of candidate schedules that use exactly $N$ calls per chunk. A candidate fixes the noise level of every call. When a model denoises video and action with separate calls, this includes the calls spent on the video and the noise level at which the video is handed to the action.

Consider first a fixed number of calls. Among the candidates in $\mathcal{S}_N$, we keep the one with the lowest exceedance fraction:
\begin{equation}
S_N^{\ast}=\arg\min_{S\in\mathcal{S}_N}p(S),\qquad p_N=p(S_N^{\ast}).
\end{equation}
Here, $S_N^{\ast}$ is the ``placement'' for $N$ calls and $p_N$ is its exceedance fraction. The noise level of a call does not change its cost, so candidates that differ only in placement run in the same time, and we keep the one closest to the reference.

We then choose the number of calls. Let $N_{\min}$ denote the smallest number of calls a model can run: one when video and action are denoised jointly, and two when they use separate calls. CliffStop adds calls one at a time from $N_{\min}$ and stops at the first $N$ that meets two conditions:
\begin{equation}
N^{\ast}=\min\bigl\{N\ge N_{\min}:\; p_N\le\alpha \ \text{ and }\ p_N-p_{N+1}\le\delta\bigr\}.
\end{equation}
The first condition requires the schedule to stay within the tolerance on all but a fraction $\alpha$ of the chunks. The second requires that one more call lowers the exceedance fraction by at most $\delta$. We refer to the values of $N$ with $p_N>\alpha$ as the ``cliff'' (Fig.~\ref{fig:cliffstop}(c)). CliffStop returns $S^{\ast}_{N^{\ast}}$, and $p_{N^{\ast}}$ is reported with it.

Algorithm~\ref{alg:cliffstop} summarizes the procedure. Each evaluation of $p(S)$ replays the $C$ recorded chunks once, and no training or closed-loop episode is involved.

When video and action are denoised by separate calls, the video calls enter $\mathcal{S}_N$ like any other call. Their effect is measured only through the action distance $d$, and the error of the generated video itself is never evaluated. The selected schedule is finally run in closed loop once, as a verification that takes no part in the selection.

\begin{algorithm}[t]
\caption{CliffStop}
\label{alg:cliffstop}
\begin{algorithmic}[1]
\Require recorded chunks $\{(o_c,\epsilon_c)\}_{c=1}^{C}$, frozen policy $\pi_\theta$, candidate sets $\mathcal{S}_N$, thresholds $\alpha$, $\delta$
\State compute the reference $a_c^{\star}$ and the tolerance $\tau_c$ for every chunk
\For{$N=N_{\min},N_{\min}+1,\dots$}
  \For{$S\in\mathcal{S}_N$}
    \State replay: $a_c(S)\gets\pi_\theta(o_c,\epsilon_c;S)$ for every chunk
    \State $p(S)\gets\frac{1}{C}\sum_c \mathbf{1}\bigl[d(a_c(S),a_c^{\star})>\tau_c\bigr]$
  \EndFor
  \State $S^{\ast}_N\gets\arg\min_{S\in\mathcal{S}_N}p(S)$,\quad $p_N\gets p(S^{\ast}_N)$
  \If{$N>N_{\min}$ \textbf{and} $p_{N-1}\le\alpha$ \textbf{and} $p_{N-1}-p_N\le\delta$}
    \State \Return $S^{\ast}_{N-1}$ and $p_{N-1}$
  \EndIf
\EndFor
\end{algorithmic}
\end{algorithm}

\begin{table*}[t]
\centering\small
\caption{LingBot-VA on RoboTwin~2.0 (50 tasks): success rates, additional training cost and denoiser speed-up. $N^v$/$N^a$ are the sampler steps per chunk for video and action, following prior work. The released LingBot-VA runs two further forwards (Sec.~\ref{sec:setup}), for 77 calls in total; CliffStop runs none beyond those listed. $\ast$ indicates results we have run; $\dagger$ denotes our estimates.}
\label{tab:lingbot}
\begin{tabularx}{\textwidth}{@{}Lccccccc@{}}
\toprule
Method & Training cost (GPU-h) & $N^v$ & $N^a$ & Clean & Rand. & Avg. & Speedup \\
\midrule
LingBot-VA (released)$^{\ast}$ & -- & 25 & 50 & 91.7 & 89.9 & 90.8 & $1.0\times$ \\
Base, fixed 2 steps/branch (reported) & 0 & 2 & 2 & 85.4 & 85.3 & 85.4 & -- \\
Base, fixed 2 steps/branch (reproduced)$^{\ast}$ & 0 & 2 & 2 & 88.2 & 85.1 & 86.7 & -- \\
AnyStep, fixed 2 steps/branch & ${\sim}10^{2}{}^{\dagger}$ & 2 & 2 & 88.6 & 89.3 & 89.0 & ${\approx}15.0\times{}^{\dagger}$ \\
\textbf{CliffStop}$^{\ast}$ & \textbf{0} & \textbf{2} & \textbf{2} & \textbf{91.0} & \textbf{89.2} & \textbf{90.1} & $\mathbf{18.3\times}$ \\
\midrule
Flash-WAM & 180 & 1 & 2 & 88.42 & 82.66 & 85.54 & $19.0\times$ \\
\textbf{CliffStop+R}$^{\ast}$ & \textbf{1.5} & \textbf{2} & \textbf{2} & \textbf{90.6} & \textbf{90.2} & \textbf{90.4} & $\mathbf{22.1\times}$ \\
\bottomrule
\end{tabularx}
\vspace{-4pt}%
\end{table*}

\subsection{CliffStop+R}
\label{sec:plusr}

CliffStop reduces the number of calls, but each remaining call still runs every transformer block. As an optional step, CliffStop+R reduces this remaining cost: with the schedule $S$ fixed, it skips blocks inside the calls and trains low-rank updates to compensate (Fig.~\ref{fig:cliffstop}(d)).

We denote by a ``cell'' a triple $(n,m,l)$ of a call $n$, a modality $m$ (video or action) and a block $l$. Skipping a cell means that block $l$ leaves the tokens of modality $m$ unchanged in call $n$. A ``mask'' $M$ is a set of skipped cells, and $a_c(S,M)$ denotes the action replayed on chunk $c$ with the cells in $M$ skipped. This indexing allows each call and each modality to keep a different subset of blocks.

The mask is built by replay on the recorded chunks. Let $\Delta(M)$ denote the mean relative deviation of $a_c(S,M)$ from $a_c(S)$ over the chunks, and let $t(G)$ denote the time saved by skipping a group of cells $G$. We first evaluate $\Delta$ for every cell skipped alone. Starting from $M_0=\emptyset$, each round then extends the mask by one group:
\begin{equation}
M_{k+1}=M_k\cup\arg\min_{G\in\mathcal{G}(M_k)}\frac{\Delta(M_k\cup G)-\Delta(M_k)}{t(G)}.
\end{equation}
Here, $\mathcal{G}(M_k)$ contains one group for each call, formed by the cells of that call that are not yet skipped and have the smallest deviation when skipped alone. Every candidate $M_k\cup G$ is replayed as a whole, so that the choice accounts for the cells already skipped. We rank candidates by the mean deviation and not by the exceedance fraction, since masks of useful size exceed the tolerance on most chunks and the fraction no longer separates them. The number of rounds is a given budget.

Since the mask differs from call to call, the compensation is also specific to each call. For every linear layer of the attention and feed-forward modules, with weight $W$, call $n$ uses
\begin{equation}
W_n=W+B_nA.
\end{equation}
Here, $W$ is frozen, $A$ is shared by all calls, and $B_n$ belongs to call $n$ and is initialized to zero.

The updates are trained to reproduce the policy without the mask. For a chunk with observation $o$ and noise $\epsilon$, let $a$ be the action of the policy without the mask, and let $\hat a$ and $\tilde a$ be the actions with the mask, with and without the updates. Let $\hat v_n$ be the velocity predicted in call $n$ with the mask and the updates, and $v_n$ the velocity that the policy without the mask predicts at the same state. We minimize
\begin{equation}
\mathcal{L}=\sum_{n}\ell(\hat v_n,v_n)+\lambda_a\,\ell(\hat a,a)+\lambda_r\,w\,\ell(\hat a,\tilde a),
\end{equation}
where $\ell$ is a Huber distance and no gradient flows through $v_n$, $a$ and $\tilde a$. Here, the first term supervises every call, the second supervises the final action, and the third keeps the action close to that of the mask alone, with a weight $w$ that decreases with the deviation of $\tilde a$ from $a$ and vanishes when the mask changes the action substantially.

At deployment, the updates are merged into the weights. Each call then runs with its own weights $W_n$, and no adapter branch remains at inference.

\section{Experiments}
\label{sec:exp}

\subsection{Experimental Setup}
\label{sec:setup}

\paragraph{Models and benchmark.}
We evaluate CliffStop on RoboTwin~2.0~\cite{robotwin2}, which provides 50 bimanual tasks under clean and randomized settings, with the released checkpoints of LingBot-VA~\cite{lingbotva2026}, Motus~\cite{motus2026} and Fast-WAM~\cite{fastwam2026}. Per chunk, the released LingBot-VA runs 25 video steps and one further forward that writes the video cache, then 50 action steps and one final padded forward whose output is not executed, for $26+51=77$ calls. Motus runs 10 joint calls. Fast-WAM runs one video call and 10 action calls. Real-world evaluation uses an AgileX ALOHA dual-arm robot on three tasks: placing an apple into a green box, placing an apple and a peach into the green box, and picking the pink object out of several fruits and placing it into the green box. We fine-tune a single LingBot-VA model on 30 teleoperated demonstrations for each of the first two tasks; the third task is not seen during training.

\begin{figure*}[t]
\centering
\includegraphics[width=\textwidth]{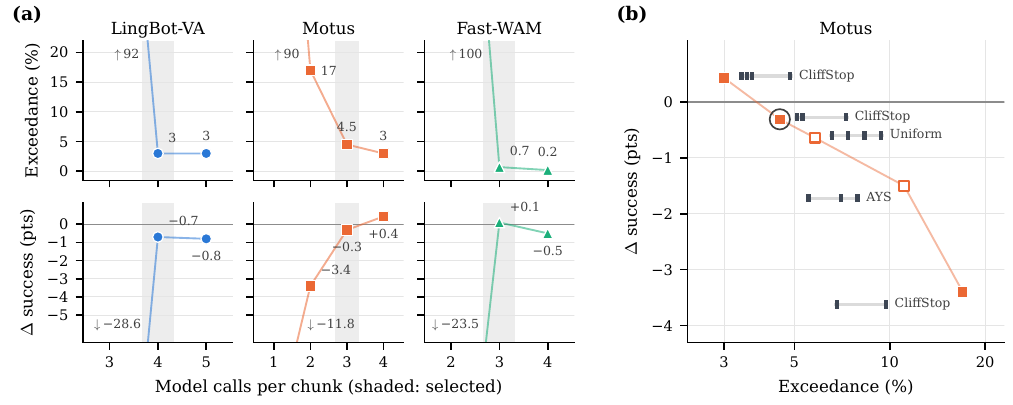}
\caption{Exceedance fraction and closed-loop success. (a) Exceedance fraction and change in success rate relative to the released policy, by call budget; shaded: selected. (b) Same quantities on Motus for CliffStop placements at 2, 3 and 4 calls (filled) and for uniform and AYS~\cite{ays2024} placements (hollow). Strips: calls on the 10-step grid ($\sigma$ from 1 to 0); circle: selected schedule.}
\label{fig:fraction_sr}
\vspace{-4pt}%
\end{figure*}

\paragraph{Schedule selection.}
For each model, we record a few hundred control chunks from
about ten tasks and replay every candidate on these chunks.
For all three models, candidate action calls use subsets of the noise levels of a 10-step uniform grid, and the fine grid of the tolerance has 50 uniform steps.
The noise term of the tolerance uses $K=8$ re-draws.
We set $\alpha=0.10$ and $\delta=0.05$ after examining the
closed-loop results on Motus, then apply both thresholds
unchanged to the other two models.
The selection is not sensitive to these values: on all three models the
exceedance fraction falls from about $90\%$ or more to below $5\%$ within two calls
(Fig.~\ref{fig:fraction_sr}(a)), and any $\alpha$ in $[0.045,\,0.17)$ with
$\delta\ge 0.015$ selects the same number of calls.
Selecting a schedule requires 1 to 9 GPU-hours of replay per
model, compared with more than 200 GPU-hours for a single
closed-loop schedule evaluation.

\paragraph{Baselines.}
We compare CliffStop with Flash-WAM~\cite{flashwam2026} and AnyStep-WAM~\cite{anystep2026}, the state-of-the-art methods for few-step WAM inference. Both report results for LingBot-VA on RoboTwin~2.0 at one or two steps per branch, which allows a direct comparison at the same number of calls. On the real robot, we compare with the same fine-tuned model run with the released schedule.

\paragraph{Evaluation.}
Every comparison is paired by task, setting and episode seed. We report success rates over 100 episodes per task and setting. Latency is measured on a single NVIDIA GH200 GPU and reported as the median over chunks. Following Flash-WAM, we report the speed-up as the ratio of the time spent in denoiser calls per chunk; we also report the whole-chunk speed-up, which includes the encoders and, on LingBot-VA, the cache write.

\begin{figure*}[t]
\centering
\includegraphics[width=\textwidth]{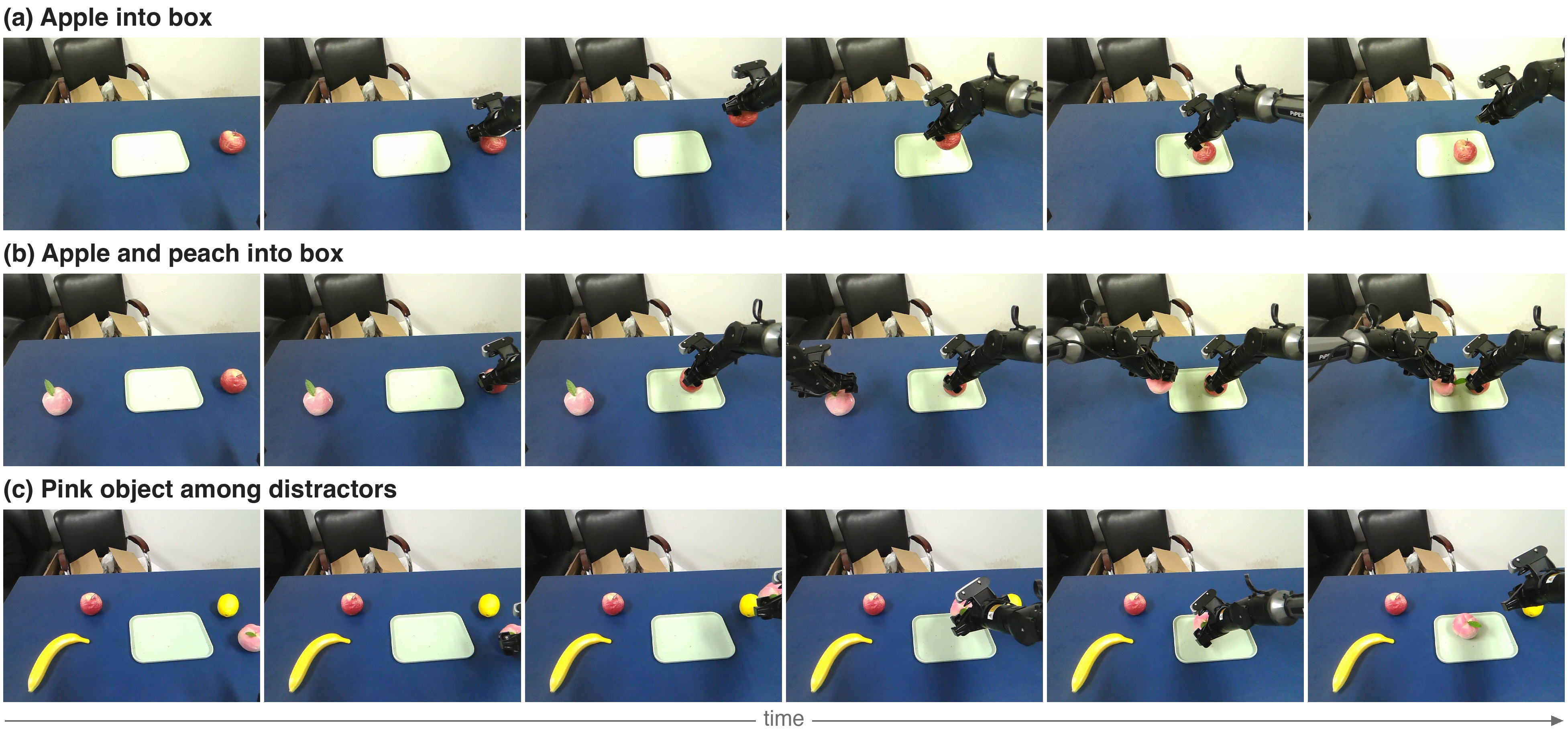}
\caption{Real-world robot rollouts for the three tasks of Table~\ref{tab:real-world}: (a) Apple into box, (b) Apple and peach into box, and (c) Pink object among distractors. Each row shows six frames in chronological order.}
\label{fig:real-world}
\vspace{-4pt}%
\end{figure*}

\subsection{Main Results}
\label{sec:main}

\paragraph{Comparison with few-step methods.}
CliffStop preserves more of the released model's success rate than uniform sampling or the AnyStep-WAM student at the same call budget, without training (Table~\ref{tab:lingbot}). With two calls per branch, it achieves an average success rate of 90.1\%, only 0.7 percentage points below the released LingBot-VA. Against its released baseline, AnyStep-WAM reports drops of 6.9 points for the base model with uniform steps and 3.3 points for its distilled student. CliffStop also achieves an $18.3\times$ denoiser-only speed-up, close to Flash-WAM's $19.0\times$, with a higher average success rate of 90.1\% versus 85.54\%. With 1.5 GPU-hours of adaptation, CliffStop+R increases the speed-up to $22.1\times$ and reaches an average success rate of 90.4\%.

\begin{table}[t]
\centering\footnotesize
\setlength{\tabcolsep}{2pt}
\caption{Released schedule and CliffStop on three models. Calls are per chunk. Speed-up: time spent in denoiser calls, with the whole-chunk speed-up in parentheses.}
\label{tab:three}
\begin{tabular}{@{}llccccc@{}}
\toprule
Model & Schedule & Calls & Clean & Rand. & Avg. & Speedup \\
\midrule
LingBot-VA & Released & 77 & 91.7 & 89.9 & 90.8 & $1.0\times$ \\
 & \textbf{CliffStop} & \textbf{4} & 91.0 & 89.2 & 90.1 & $\mathbf{18.3\times}$ ($8.7\times$) \\
\midrule
Motus & Released & 10 & 87.6 & 86.2 & 86.9 & $1.0\times$ \\
 & \textbf{CliffStop} & \textbf{3} & 87.6 & 85.5 & 86.6 & $\mathbf{3.6\times}$ ($3.3\times$) \\
\midrule
Fast-WAM & Released & 11 & 92.6 & 91.2 & 91.9 & $1.0\times$ \\
 & \textbf{CliffStop} & \textbf{3} & 92.8 & 91.1 & 92.0 & $\mathbf{4.7\times}$ ($2.4\times$) \\
\bottomrule
\end{tabular}
\vspace{-4pt}%
\end{table}

\paragraph{Results across WAMs.}
CliffStop reduces inference cost across all three WAMs while
keeping average success rates within 0.7 percentage points of
their released counterparts (Table~\ref{tab:three}).
The selected schedules use 3 calls per chunk on Motus and Fast-WAM
and 4 on LingBot-VA, where the released schedule runs 77.
On LingBot-VA, the 4 calls are two video calls, the second of which
writes the cache, and two action calls; the padded forward is omitted,
which leaves the actions unchanged.
Whole-chunk speed-ups range from
$2.4\times$ to $8.7\times$.
The denoiser-only speed-ups are larger,
from
$3.6\times$ to $18.3\times$, because whole-chunk latency
also includes computation outside the denoising calls.

\begin{figure*}[t]
\centering
\includegraphics[width=\textwidth]{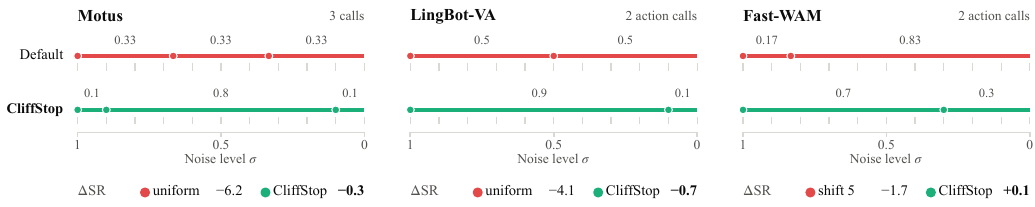}
\caption{\textbf{Placement at a fixed number of calls.} Each line spans the noise level from $\sigma=1$ to $\sigma=0$. Dots mark the action calls and the numbers give the length of each step; grey ticks show the 10-step uniform grid from which the candidates are drawn. For each model, the default spacing (red) and the placement selected by CliffStop (green) use the same number of calls. The change in average success rate ($\Delta$SR) on RoboTwin~2.0 relative to the released schedule is given below each panel, in points. Only the action calls are shown: the video calls of LingBot-VA and Fast-WAM are omitted, and Motus denoises video and action in the same calls.}
\label{fig:placement}
\vspace{-8pt}%
\end{figure*}

\begin{table}[t]
\centering\small
\caption{Real-world results with the same fine-tuned LingBot-VA model. Entries are successful trials / total trials. Each task uses 40 distinct seeds, paired across the released schedule and CliffStop. The third task is unseen during fine-tuning.}
\label{tab:real-world}
\setlength{\tabcolsep}{4pt}
\begin{tabularx}{\columnwidth}{@{}Lcc@{}}
\toprule
Task & Released & CliffStop \\
\midrule
Apple into box & 39/40 & 40/40 \\
Apple and peach into box & 26/40 & 26/40 \\
Pink object among distractors & 32/40 & 32/40 \\
\midrule
Total & 97/120 & 98/120 \\
\bottomrule
\end{tabularx}
\vspace{-4pt}%
\end{table}

\paragraph{Real-world experiments.}
We apply the schedule selected on RoboTwin~2.0 to the fine-tuned model on the real robot without modifying the schedule (Fig.~\ref{fig:real-world}).
For each task, we evaluate both schedules with 40 distinct random seeds, using the same seed for the released schedule and CliffStop in each paired trial.
As shown in Table~\ref{tab:real-world}, CliffStop matches or slightly exceeds the released schedule's success count on all three tasks.
These results support the transfer of the simulation-selected schedule to a fine-tuned model and to a task unseen during fine-tuning, with 19.25$\times$ fewer denoiser calls per chunk.
With one fewer call, the policy also degrades on the real robot, consistent with the simulation results. On the first task, it succeeded in only 1 of 8 trials. For safety, we discontinued further testing after the robot's low-level protection mechanism was triggered.

\subsection{Analysis and Ablations}
\label{sec:analysis} Motus is our development model: the thresholds $\alpha$ and $\delta$ were set on it, and the detailed analyses below (Fig.~\ref{fig:fraction_sr}(b), Table~\ref{tab:plusr}) are run on it.
LingBot-VA and Fast-WAM are evaluated with the method and thresholds unchanged.

\paragraph{Exceedance fraction and closed-loop success.}
The exceedance fraction measures how closely a schedule reproduces the actions of the released policy, not its task success.
On all three models, the schedules that keep it low also keep the success rate.
Figure~\ref{fig:fraction_sr}(a) shows the selected schedule of each model together with its
neighbors that use one fewer or one more model call.
At the selected schedules the exceedance fraction is at most $4.5\%$, and the success rate
stays close to that of the released policy (Table~\ref{tab:three}).
Adding a call changes little: the exceedance fraction remains at or below $3\%$, and the
success rate moves by at most $0.7$ points relative to the selected schedule.
Removing a call, in contrast, crosses a cliff.
For LingBot-VA and Fast-WAM the exceedance fraction jumps above $90\%$ and the success
rate collapses by $28.6$ and $23.5$ points, respectively.
Motus degrades in two stages: the exceedance fraction first rises to $17\%$ with a
$3.4$-point loss, and then exceeds $90\%$ with an $11.8$-point loss once a second call is removed.
The selected schedule is therefore the cheapest one that preserves the released policy's
performance.
Figure~\ref{fig:fraction_sr}(b) compares five Motus schedules from CliffStop, uniform spacing and AYS:
their change in success rate decreases monotonically with the
exceedance fraction, from $+0.4$ points at $3\%$ to $-3.4$ points at $17\%$.
These results support using the exceedance fraction to select schedules that preserve the released policy's performance.

\paragraph{Placement.}
CliffStop selects both the number of calls and their placement.
To isolate the effect of placement, we fix the number of calls at the selected value and change only where the calls are placed (Fig.~\ref{fig:placement}).
With the spacing of the released sampler applied to the same number of calls (uniform for Motus and LingBot-VA, shifted for Fast-WAM), the success rate changes by $-6.2$ points on Motus, $-4.1$ on LingBot-VA (Table~\ref{tab:lingbot}) and $-1.7$ on Fast-WAM.
With the placement selected by CliffStop, it changes by $-0.3$, $-0.7$ and $+0.1$ points.
Schedule optimizers such as AYS~\cite{ays2024} also choose a placement, but they require the number of steps to be given in advance and provide no criterion for choosing it.
The two choices made by CliffStop are separable: it can supply only the number of calls, and the placement can then be chosen by another optimizer.
Given the number of calls selected by CliffStop, the AYS placement changes the success rate by $-1.5$, $-0.7$ and $-0.2$ points on the three models.
The exceedance fraction separates these placements offline: on Motus it is $11.1\%$ for AYS and $4.5\%$ for the selected placement (Fig.~\ref{fig:fraction_sr}(b)).

\paragraph{CliffStop+R.}
Starting from the schedule selected by CliffStop, we can reduce chunk latency by removing another call or by skipping blocks within the remaining calls.
We compare the two reductions on Motus (Table~\ref{tab:plusr}).
Without training, removing a call costs 3.4 points, while block skipping costs 36.0 points.
Low-rank adaptation reverses this order: the loss from the removed call is not recovered and stays at 3.8 points, while block skipping returns to within 0.4 points of the released model.
The drop before training thus does not indicate which reduction can be repaired.

\begin{table}[t]
\centering\small
\caption{Two ways to go below selected schedule on Motus. Entries are drops in average success rate on RoboTwin~2.0 relative to the released model, in points, before \& after low-rank adaptation.}
\label{tab:plusr}
\begin{tabularx}{\linewidth}{@{}Lcc@{}}
\toprule
Motus & No training & After adaptation \\
\midrule
One fewer call & 3.4 & 3.8 \\
Block skipping (CliffStop+R) & 36.0 & \textbf{0.4} \\
\bottomrule
\end{tabularx}
\vspace{-4pt}%
\end{table}

CliffStop+R therefore keeps the selected schedule and reduces the depth of its calls.
After 1.5 and 9 GPU-hours of training, respectively, LingBot-VA and Motus are within 0.4 percentage points of their released models, with whole-chunk speed-ups of $9.4\times$ and $4.0\times$.

\paragraph{Limitations}

The exceedance fraction measures action deviation from the reference, rather than task success.
It may therefore reject schedules that produce different actions yet perform equally well or better.
CliffStop targets fidelity to the reference and does not directly optimize task success.
Although our experiments show that low exceedance fractions coincide with preserved success rates, this empirical relation provides no guarantee, and the selected schedule still requires one closed-loop evaluation as verification.

The gain of CliffStop+R over CliffStop is modest, a further $1.2\times$ speed-up of the remaining denoiser calls on both models, and it comes at a memory cost: one set of merged weights is stored for each call, which adds 29\,GiB of GPU memory on LingBot-VA and 22\,GiB on Motus. One way to reduce the additional GPU memory usage is to fine-tune a single model shared across all calls. We leave this approach to future work. Our real-world evaluation covers one model on one robot with three tasks; broader real-world validation remains to be done.

\section{Conclusion}

How many denoising steps do world-action models need? For the three released models we study, the answer is three to four denoiser calls per chunk. We presented CliffStop, a training-free rule that finds this number and the placement of the calls without closed-loop search. The selected schedules closely match the released success rates on RoboTwin~2.0, and the schedule selected in simulation transfers to a real robot. When a small training budget is available, CliffStop+R further reduces the depth of the remaining calls. We hope that CliffStop will help find the number of steps that released world-action models need, and help future models ship with it from the start.

{\small\bibliographystyle{ieeenat_fullname}\bibliography{refs}}

\clearpage
\appendix
\setcounter{table}{0}
\setcounter{figure}{0}
\renewcommand{\thetable}{S\arabic{table}}
\renewcommand{\thefigure}{S\arabic{figure}}
\renewcommand{\theHtable}{S\arabic{table}}
\renewcommand{\theHfigure}{S\arabic{figure}}
\setlength{\intextsep}{8pt}
\raggedbottom
\suppressfloats[t]

\section{Selected schedules}
\label{app:schedules}

Table~\ref{tab:schedules} lists the noise levels $\sig$ of the denoiser calls in the schedule selected for each model.

\begin{table}[H]
\centering\footnotesize
\caption{Noise levels $\sig$ of the denoiser calls in the selected schedules. On Motus, video and action share the same calls.}
\label{tab:schedules}
\begin{tabular*}{\columnwidth}{@{\extracolsep{\fill}}lllc@{}}
\toprule
Model & Video calls & Action calls & Calls \\
\midrule
LingBot-VA & $1,\ 0.882$ & $1,\ 0.1$ & 4 \\
Motus & $1,\ 0.9,\ 0.1$ & $1,\ 0.9,\ 0.1$ & 3 \\
Fast-WAM & $1$ & $1,\ 0.3$ & 3 \\
\bottomrule
\end{tabular*}
\end{table}

\section{Exceedance fraction and success rate}
\label{app:fraction}

Table~\ref{tab:fraction} lists the exceedance fraction $p$ and the change in average success rate ($\Delta$SR) of the schedules evaluated in closed loop.

\begin{table}[H]
\centering\footnotesize
\setlength{\tabcolsep}{4pt}
\caption{Exceedance fraction $p$ and change in average success rate ($\Delta$SR, in points) relative to the released schedule. \emph{Default} is the spacing of the released sampler.}
\label{tab:fraction}
\begin{tabular*}{\columnwidth}{@{\extracolsep{\fill}}llccc@{}}
\toprule
Model & Placement & Calls & $p$ (\%) & $\Delta$SR \\
\midrule
LingBot-VA & CliffStop & 4 & 3.0 & $-0.7$ \\
 & AYS & 4 & 9.6 & $-0.7$ \\
 & Default & 4 & 71.1 & $-4.1$ \\
 & CliffStop & 3 & $>90$ & $-28.6$ \\
\midrule
Motus & CliffStop & 3 & 4.5 & $-0.3$ \\
 & AYS & 3 & 11.1 & $-1.5$ \\
 & CliffStop & 2 & 17 & $-3.4$ \\
 & Default & 3 & 27.0 & $-6.2$ \\
 & CliffStop & 1 & $>90$ & $-11.8$ \\
\midrule
Fast-WAM & CliffStop & 3 & 0.7 & $+0.1$ \\
 & AYS & 3 & 9.2 & $-0.2$ \\
 & Default & 3 & 44.7 & $-1.7$ \\
 & CliffStop & 2 & $>90$ & $-23.5$ \\
\bottomrule
\end{tabular*}
\end{table}

\section{CliffStop+R implementation details}
\label{app:plusr}

Table~\ref{tab:plusr-masks} lists the blocks skipped in each call, and Table~\ref{tab:plusr-train} lists the training settings. Both masks come from the same search (Sec.~\ref{sec:plusr}), which can skip a block for all branches or for the video branch only. On LingBot-VA, it selects only skips for all branches. On Motus, it selects skips in all three calls, some for the video branch only.

\begin{table}[H]
\centering\footnotesize
\caption{Blocks skipped by CliffStop+R in each call of the schedules in Table~\ref{tab:schedules}. Calls are identified by their noise level $\sig$; calls that are not listed skip no block. On LingBot-VA, every skip is for all branches.}
\label{tab:plusr-masks}
\begin{tabular*}{\columnwidth}{@{\extracolsep{\fill}}lll@{}}
\toprule
\multicolumn{3}{@{}l}{\textit{LingBot-VA}} \\
Call & \multicolumn{2}{l}{Skipped blocks} \\
\midrule
Video, $\sig=1$ & \multicolumn{2}{l}{2--5, 20, 22--24, 26--29} \\
Action, $\sig=1$ & \multicolumn{2}{l}{3--5, 7--9, 11, 18, 21--23, 26} \\
\midrule
\multicolumn{3}{@{}l}{\textit{Motus}} \\
Call & All branches & Video branch only \\
\midrule
$\sig=1$ & 2, 3, 6, 20, 24--27 & 21--23, 29 \\
$\sig=0.9$ & 4, 23--25 & 22, 26--28 \\
$\sig=0.1$ & 3, 4, 26, 27 & 24, 25, 28, 29 \\
\bottomrule
\end{tabular*}
\end{table}

\begin{table}[H]
\centering\footnotesize
\caption{Training settings of CliffStop+R. Both models use the weight $w=\max(0,\,1-d/0.035)$, where $d=\lVert\tilde a-a\rVert/\lVert a\rVert$ is the relative deviation of the action with the mask alone.}
\label{tab:plusr-train}
\begin{tabular*}{\columnwidth}{@{\extracolsep{\fill}}lll@{}}
\toprule
 & LingBot-VA & Motus \\
\midrule
LoRA rank & 32 & 32 \\
LoRA layers & 300 & 540 \\
Trainable parameters & 201.5M & 255.6M \\
Optimizer & AdamW & AdamW \\
Weight decay & 0 & 0 \\
Learning rate & $10^{-4}$ & $10^{-4}$ \\
Warm-up updates & 50 & 50 \\
Learning-rate schedule & Cosine decay & Cosine decay \\
Gradient clipping & 1.0 & 1.0 \\
Updates & 1{,}700 & 1{,}700 \\
Batch size & 1 chunk & 1 frame \\
$\lambda_a$, $\lambda_r$ & 12, 2 & 12, 2 \\
Huber threshold & $10^{-3}$ & $10^{-3}$ \\
Training episodes (tasks) & 392 (49) & 3{,}000 (50) \\
Training time (GPU-h) & 1.5 & 9 \\
\bottomrule
\end{tabular*}
\end{table}

\clearpage
\section{Per-task results}
\label{app:pertask}

Tables~\ref{tab:pertask_lingbot}, \ref{tab:pertask_motus} and~\ref{tab:pertask_fastwam} give the per-task success rates behind Table~\ref{tab:three}.

\begin{table}[H]
\centering\scriptsize
\setlength{\tabcolsep}{3pt}
\caption{Task-wise comparison of LingBot-VA~\cite{lingbotva2026} with its released schedule (77 calls per chunk) and with CliffStop (4 calls per chunk) across the 50 RoboTwin~2.0 tasks. Entries are success rates (\%) over 100 episodes. Bold marks the higher success rate within each row and setting, including ties.}
\label{tab:pertask_lingbot}
\begin{tabular*}{\columnwidth}{@{\extracolsep{\fill}}lcccc@{}}
\toprule
 & \multicolumn{2}{c}{Released} & \multicolumn{2}{c}{CliffStop} \\
\cmidrule(lr){2-3}\cmidrule(l){4-5}
Task & Clean & Rand. & Clean & Rand. \\
\midrule
Adjust Bottle & 97 & 97 & \textbf{98} & \textbf{100} \\
Beat Block Hammer & 98 & \textbf{99} & \textbf{99} & \textbf{99} \\
Blocks Ranking RGB & \textbf{98} & \textbf{96} & 92 & 95 \\
Blocks Ranking Size & \textbf{96} & \textbf{91} & 93 & 85 \\
Click Alarmclock & \textbf{100} & \textbf{100} & 99 & \textbf{100} \\
Click Bell & \textbf{100} & 99 & \textbf{100} & \textbf{100} \\
Dump Bin Bigbin & 94 & \textbf{99} & \textbf{96} & \textbf{99} \\
Grab Roller & \textbf{100} & \textbf{100} & \textbf{100} & 99 \\
Handover Block & \textbf{100} & \textbf{89} & 97 & \textbf{89} \\
Handover Mic & \textbf{91} & \textbf{95} & 82 & 92 \\
Hanging Mug & 28 & 27 & \textbf{33} & \textbf{30} \\
Lift Pot & \textbf{100} & \textbf{99} & \textbf{100} & \textbf{99} \\
Move Can Pot & \textbf{93} & 83 & \textbf{93} & \textbf{96} \\
Move Pillbottle Pad & \textbf{100} & 98 & 99 & \textbf{99} \\
Move Playingcard Away & \textbf{100} & \textbf{100} & \textbf{100} & \textbf{100} \\
Move Stapler Pad & \textbf{72} & \textbf{61} & 48 & 51 \\
Open Laptop & \textbf{97} & \textbf{93} & \textbf{97} & \textbf{93} \\
Open Microwave & 58 & \textbf{83} & \textbf{82} & \textbf{83} \\
Pick Diverse Bottles & 92 & \textbf{89} & \textbf{94} & 71 \\
Pick Dual Bottles & \textbf{100} & \textbf{95} & \textbf{100} & 90 \\
Place A2b Left & \textbf{96} & \textbf{92} & 95 & 88 \\
Place A2b Right & \textbf{96} & \textbf{95} & \textbf{96} & 93 \\
Place Bread Basket & 94 & \textbf{93} & \textbf{95} & 92 \\
Place Bread Skillet & \textbf{94} & \textbf{92} & \textbf{94} & 90 \\
Place Burger Fries & 94 & 91 & \textbf{95} & \textbf{93} \\
Place Can Basket & 77 & 79 & \textbf{85} & \textbf{81} \\
Place Cans Plasticbox & \textbf{99} & \textbf{100} & \textbf{99} & \textbf{100} \\
Place Container Plate & \textbf{98} & \textbf{99} & \textbf{98} & 94 \\
Place Dual Shoes & \textbf{90} & \textbf{84} & 80 & 80 \\
Place Empty Cup & \textbf{100} & \textbf{100} & \textbf{100} & \textbf{100} \\
Place Fan & \textbf{94} & 88 & 89 & \textbf{89} \\
Place Mouse Pad & 94 & \textbf{100} & \textbf{100} & \textbf{100} \\
Place Object Basket & \textbf{90} & \textbf{86} & 88 & 82 \\
Place Object Scale & \textbf{99} & \textbf{97} & 98 & 93 \\
Place Object Stand & \textbf{98} & \textbf{97} & 94 & 96 \\
Place Phone Stand & \textbf{97} & \textbf{98} & \textbf{97} & 97 \\
Place Shoe & \textbf{99} & \textbf{96} & 98 & 94 \\
Press Stapler & \textbf{88} & \textbf{87} & 84 & 86 \\
Put Bottles Dustbin & 76 & 79 & \textbf{80} & \textbf{84} \\
Put Object Cabinet & \textbf{90} & 75 & 88 & \textbf{81} \\
Rotate QRcode & \textbf{95} & 95 & \textbf{95} & \textbf{97} \\
Scan Object & \textbf{96} & \textbf{93} & 89 & 82 \\
Shake Bottle & 99 & \textbf{99} & \textbf{100} & 98 \\
Shake Bottle Horizontally & \textbf{100} & \textbf{99} & \textbf{100} & 98 \\
Stack Blocks Three & \textbf{96} & \textbf{95} & \textbf{96} & 89 \\
Stack Blocks Two & \textbf{100} & \textbf{98} & 99 & 96 \\
Stack Bowls Three & \textbf{88} & 76 & 73 & \textbf{81} \\
Stack Bowls Two & \textbf{90} & 91 & \textbf{90} & \textbf{92} \\
Stamp Seal & 90 & 86 & \textbf{96} & \textbf{90} \\
Turn Switch & 52 & 43 & \textbf{58} & \textbf{54} \\
\midrule
Average & \textbf{91.66} & \textbf{89.92} & 91.02 & 89.20 \\
\bottomrule
\end{tabular*}
\end{table}

\begin{table}[H]
\centering\scriptsize
\setlength{\tabcolsep}{3pt}
\caption{Task-wise comparison of Motus~\cite{motus2026} with its released schedule (10 calls per chunk) and with CliffStop (3 calls per chunk) across the 50 RoboTwin~2.0 tasks. Entries are success rates (\%) over 100 episodes. Bold marks the higher success rate within each row and setting, including ties.}
\label{tab:pertask_motus}
\begin{tabular*}{\columnwidth}{@{\extracolsep{\fill}}lcccc@{}}
\toprule
 & \multicolumn{2}{c}{Released} & \multicolumn{2}{c}{CliffStop} \\
\cmidrule(lr){2-3}\cmidrule(l){4-5}
Task & Clean & Rand. & Clean & Rand. \\
\midrule
Adjust Bottle & \textbf{89} & 88 & 87 & \textbf{89} \\
Beat Block Hammer & \textbf{95} & \textbf{89} & 91 & 87 \\
Blocks Ranking RGB & \textbf{100} & \textbf{94} & 98 & 91 \\
Blocks Ranking Size & \textbf{78} & \textbf{69} & \textbf{78} & 64 \\
Click Alarmclock & \textbf{100} & 99 & 99 & \textbf{100} \\
Click Bell & \textbf{100} & \textbf{100} & 99 & \textbf{100} \\
Dump Bin Bigbin & 95 & \textbf{94} & \textbf{99} & \textbf{94} \\
Grab Roller & \textbf{100} & \textbf{100} & 99 & \textbf{100} \\
Handover Block & \textbf{84} & \textbf{75} & 73 & 73 \\
Handover Mic & \textbf{77} & \textbf{70} & 69 & 67 \\
Hanging Mug & \textbf{27} & 36 & \textbf{27} & \textbf{37} \\
Lift Pot & \textbf{99} & \textbf{99} & \textbf{99} & \textbf{99} \\
Move Can Pot & 37 & 76 & \textbf{42} & \textbf{77} \\
Move Pillbottle Pad & \textbf{95} & 94 & \textbf{95} & \textbf{95} \\
Move Playingcard Away & 96 & 96 & \textbf{99} & \textbf{97} \\
Move Stapler Pad & 79 & \textbf{82} & \textbf{84} & 71 \\
Open Laptop & \textbf{96} & 88 & \textbf{96} & \textbf{89} \\
Open Microwave & \textbf{91} & 90 & 87 & \textbf{91} \\
Pick Diverse Bottles & 85 & 85 & \textbf{90} & \textbf{87} \\
Pick Dual Bottles & \textbf{96} & 91 & \textbf{96} & \textbf{93} \\
Place A2b Left & \textbf{82} & \textbf{81} & 80 & 77 \\
Place A2b Right & \textbf{84} & \textbf{82} & 83 & 77 \\
Place Bread Basket & 91 & \textbf{96} & \textbf{97} & 94 \\
Place Bread Skillet & 90 & 91 & \textbf{93} & \textbf{93} \\
Place Burger Fries & \textbf{100} & 98 & 97 & \textbf{100} \\
Place Can Basket & \textbf{88} & 75 & 83 & \textbf{77} \\
Place Cans Plasticbox & 97 & 97 & \textbf{99} & \textbf{99} \\
Place Container Plate & \textbf{99} & 99 & \textbf{99} & \textbf{100} \\
Place Dual Shoes & \textbf{92} & 85 & 90 & \textbf{86} \\
Place Empty Cup & 98 & 99 & \textbf{99} & \textbf{100} \\
Place Fan & 90 & \textbf{85} & \textbf{94} & 76 \\
Place Mouse Pad & \textbf{67} & \textbf{68} & \textbf{67} & \textbf{68} \\
Place Object Basket & 79 & 86 & \textbf{85} & \textbf{88} \\
Place Object Scale & 84 & \textbf{86} & \textbf{85} & 84 \\
Place Object Stand & 97 & 98 & \textbf{98} & \textbf{100} \\
Place Phone Stand & 90 & 84 & \textbf{93} & \textbf{86} \\
Place Shoe & \textbf{99} & 99 & 98 & \textbf{100} \\
Press Stapler & 95 & \textbf{99} & \textbf{97} & \textbf{99} \\
Put Bottles Dustbin & \textbf{88} & \textbf{72} & 83 & 64 \\
Put Object Cabinet & 56 & \textbf{39} & \textbf{58} & 35 \\
Rotate QRcode & \textbf{83} & \textbf{73} & 81 & 67 \\
Scan Object & 71 & \textbf{70} & \textbf{72} & 63 \\
Shake Bottle & \textbf{100} & 97 & 99 & \textbf{99} \\
Shake Bottle Horizontally & \textbf{100} & 97 & 99 & \textbf{98} \\
Stack Blocks Three & 88 & 95 & \textbf{94} & \textbf{97} \\
Stack Blocks Two & \textbf{100} & 97 & 97 & \textbf{99} \\
Stack Bowls Three & \textbf{83} & \textbf{82} & 80 & 81 \\
Stack Bowls Two & \textbf{97} & 96 & 96 & \textbf{98} \\
Stamp Seal & \textbf{98} & 94 & 96 & \textbf{95} \\
Turn Switch & 75 & \textbf{75} & \textbf{81} & 74 \\
\midrule
Average & \textbf{87.60} & \textbf{86.20} & \textbf{87.60} & 85.50 \\
\bottomrule
\end{tabular*}
\end{table}

\begin{table}[H]
\centering\scriptsize
\setlength{\tabcolsep}{3pt}
\caption{Task-wise comparison of Fast-WAM~\cite{fastwam2026} with its released schedule (11 calls per chunk) and with CliffStop (3 calls per chunk) across the 50 RoboTwin~2.0 tasks. Entries are success rates (\%) over 100 episodes. Bold marks the higher success rate within each row and setting, including ties.}
\label{tab:pertask_fastwam}
\begin{tabular*}{\columnwidth}{@{\extracolsep{\fill}}lcccc@{}}
\toprule
 & \multicolumn{2}{c}{Released} & \multicolumn{2}{c}{CliffStop} \\
\cmidrule(lr){2-3}\cmidrule(l){4-5}
Task & Clean & Rand. & Clean & Rand. \\
\midrule
Adjust Bottle & 99 & \textbf{100} & \textbf{100} & 99 \\
Beat Block Hammer & \textbf{100} & \textbf{97} & \textbf{100} & 96 \\
Blocks Ranking RGB & \textbf{100} & \textbf{100} & \textbf{100} & 99 \\
Blocks Ranking Size & \textbf{98} & \textbf{98} & 92 & \textbf{98} \\
Click Alarmclock & 98 & 99 & \textbf{100} & \textbf{100} \\
Click Bell & \textbf{100} & 99 & 99 & \textbf{100} \\
Dump Bin Bigbin & \textbf{96} & 97 & \textbf{96} & \textbf{99} \\
Grab Roller & \textbf{99} & \textbf{99} & \textbf{99} & \textbf{99} \\
Handover Block & 99 & 70 & \textbf{100} & \textbf{75} \\
Handover Mic & \textbf{99} & \textbf{100} & 96 & \textbf{100} \\
Hanging Mug & \textbf{57} & 54 & 54 & \textbf{60} \\
Lift Pot & \textbf{100} & \textbf{100} & \textbf{100} & \textbf{100} \\
Move Can Pot & 82 & \textbf{92} & \textbf{87} & 91 \\
Move Pillbottle Pad & \textbf{100} & \textbf{97} & \textbf{100} & 96 \\
Move Playingcard Away & \textbf{99} & \textbf{100} & \textbf{99} & \textbf{100} \\
Move Stapler Pad & 72 & \textbf{68} & \textbf{79} & 62 \\
Open Laptop & \textbf{100} & 99 & 99 & \textbf{100} \\
Open Microwave & \textbf{91} & \textbf{44} & 84 & 41 \\
Pick Diverse Bottles & \textbf{82} & 91 & 80 & \textbf{93} \\
Pick Dual Bottles & \textbf{100} & 92 & \textbf{100} & \textbf{95} \\
Place A2b Left & 95 & 92 & \textbf{98} & \textbf{94} \\
Place A2b Right & \textbf{97} & \textbf{92} & 95 & 91 \\
Place Bread Basket & \textbf{92} & 94 & 89 & \textbf{96} \\
Place Bread Skillet & 94 & \textbf{96} & \textbf{95} & \textbf{96} \\
Place Burger Fries & 96 & 99 & \textbf{99} & \textbf{100} \\
Place Can Basket & \textbf{76} & \textbf{68} & 71 & 66 \\
Place Cans Plasticbox & 98 & \textbf{100} & \textbf{100} & \textbf{100} \\
Place Container Plate & \textbf{99} & \textbf{100} & 98 & 96 \\
Place Dual Shoes & 88 & \textbf{92} & \textbf{91} & 89 \\
Place Empty Cup & 99 & \textbf{99} & \textbf{100} & \textbf{99} \\
Place Fan & \textbf{94} & \textbf{97} & 93 & 92 \\
Place Mouse Pad & 84 & \textbf{83} & \textbf{89} & \textbf{83} \\
Place Object Basket & 85 & \textbf{86} & \textbf{86} & 84 \\
Place Object Scale & 88 & \textbf{94} & \textbf{93} & 90 \\
Place Object Stand & 89 & 92 & \textbf{90} & \textbf{94} \\
Place Phone Stand & 94 & 98 & \textbf{97} & \textbf{99} \\
Place Shoe & \textbf{94} & \textbf{98} & \textbf{94} & 97 \\
Press Stapler & \textbf{98} & \textbf{100} & 96 & 98 \\
Put Bottles Dustbin & 90 & 91 & \textbf{93} & \textbf{92} \\
Put Object Cabinet & 89 & \textbf{90} & \textbf{97} & \textbf{90} \\
Rotate QRcode & 91 & 89 & \textbf{93} & \textbf{90} \\
Scan Object & \textbf{99} & \textbf{95} & 92 & 94 \\
Shake Bottle & \textbf{100} & \textbf{99} & \textbf{100} & \textbf{99} \\
Shake Bottle Horizontally & \textbf{99} & 99 & \textbf{99} & \textbf{100} \\
Stack Blocks Three & \textbf{98} & \textbf{99} & \textbf{98} & 97 \\
Stack Blocks Two & 99 & \textbf{99} & \textbf{100} & \textbf{99} \\
Stack Bowls Three & 85 & \textbf{82} & \textbf{92} & 80 \\
Stack Bowls Two & \textbf{99} & 92 & 96 & \textbf{97} \\
Stamp Seal & \textbf{90} & \textbf{93} & \textbf{90} & \textbf{93} \\
Turn Switch & \textbf{62} & \textbf{57} & 54 & \textbf{57} \\
\midrule
Average & 92.64 & \textbf{91.22} & \textbf{92.84} & 91.10 \\
\bottomrule
\end{tabular*}
\end{table}

\section{Understanding branch of Motus}
\label{app:motus}

Motus, our development model, has a third branch besides video and action: an understanding branch, whose input is the same at every denoiser call. A schedule on Motus therefore also specifies the calls in which this branch is evaluated, in the same way as it specifies the video calls of LingBot-VA (Sec.~\ref{sec:rule}). In the schedule of Table~\ref{tab:schedules}, the understanding branch is evaluated in the first call, and the two later calls reuse its keys and values. The released sampler evaluates it in all 10 calls. LingBot-VA and Fast-WAM have no understanding branch, so this choice does not arise for them.

\end{document}